\documentclass[letterpaper]{article} 
\usepackage[preprint]{aaai2027} 
\usepackage[hyphens]{url} 
\usepackage{graphicx} 
\usepackage{natbib} 
\usepackage{caption} 
\usepackage{booktabs}
\usepackage{amsmath,amssymb}
\usepackage{multirow}

\title{DGTune: Dynamic Hierarchical Gradient Aggregation for Multi-Dimensional Tutor Model Optimization}
\author{
Zhiwei Zhang\textsuperscript{\rm 1},
Jianrong Wang\textsuperscript{\rm 1}\corresponding,
Kequan Chen\textsuperscript{\rm 2},
Dengcheng Hu\textsuperscript{\rm 1},
Jianling Li\textsuperscript{\rm 3}
}

\affiliations{
\textsuperscript{\rm 1}College of Intelligence and Computing, Tianjin University, Tianjin, China\\
\textsuperscript{\rm 2}School of Software Engineering, Sun Yat-sen University, China\\
\textsuperscript{\rm 3}National University of Defense Technology, Changsha, China\\
zzw202567@tju.edu.cn, wjr@tju.edu.cn, chenkq25@mail2.sysu.edu.cn, hdc@tju.edu.cn, jianlingl@nudt.edu.cn
}

\begin{document}
\maketitle

\begin{abstract}
Large language models are increasingly adapted to serve as tutor models that provide guidance to students.
Existing tutor model training methods often optimize a single pedagogical objective or provide optimization signals for only a limited subset of pedagogical dimensions, which may enhance the targeted capabilities at the expense of others.
To address this problem, we propose DGTune, a tutor model training method that jointly optimizes tutoring ability across multiple pedagogical dimensions.
Building on an existing pedagogical taxonomy, DGTune models tutor response quality along multiple interrelated pedagogical dimensions and constructs a separate optimization objective for each dimension.
To capture the heterogeneous gradient relationships among these objectives, DGTune further incorporates Dynamic Hierarchical Conflict-Averse Aggregation (DHCA), which dynamically groups gradients according to their similarity and performs intra- and inter-group conflict-aware aggregation.
Experiments across multiple datasets demonstrate that DGTune outperforms competing methods on most evaluated pedagogical dimensions.

\end{abstract}

\section{Introduction}

Large language models (LLMs) are increasingly used as tutor models to provide adaptive guidance in education~\citep{Maurya2025Unifying,Macina2023MathDial,Liu2024SocraticLM,Scarlatos2025Training,DinucuJianu2025PedagogicalRL}.
Unlike standard question-answering models that directly generate answers, an effective tutor model should not only produce correct instructional content, but also provide suitable hints, follow-up questions, and explanations based on the student's current response and dialogue history, helping the student advance their reasoning and understanding. An existing evaluation taxonomy~\citep{Maurya2025Unifying} decomposes tutoring ability into multiple interrelated pedagogical dimensions, such as mistake identification and guidance, motivating the joint optimization of tutor performance across these dimensions.

\begin{figure}[!t]
\centering
\includegraphics[
  width=\columnwidth,
]{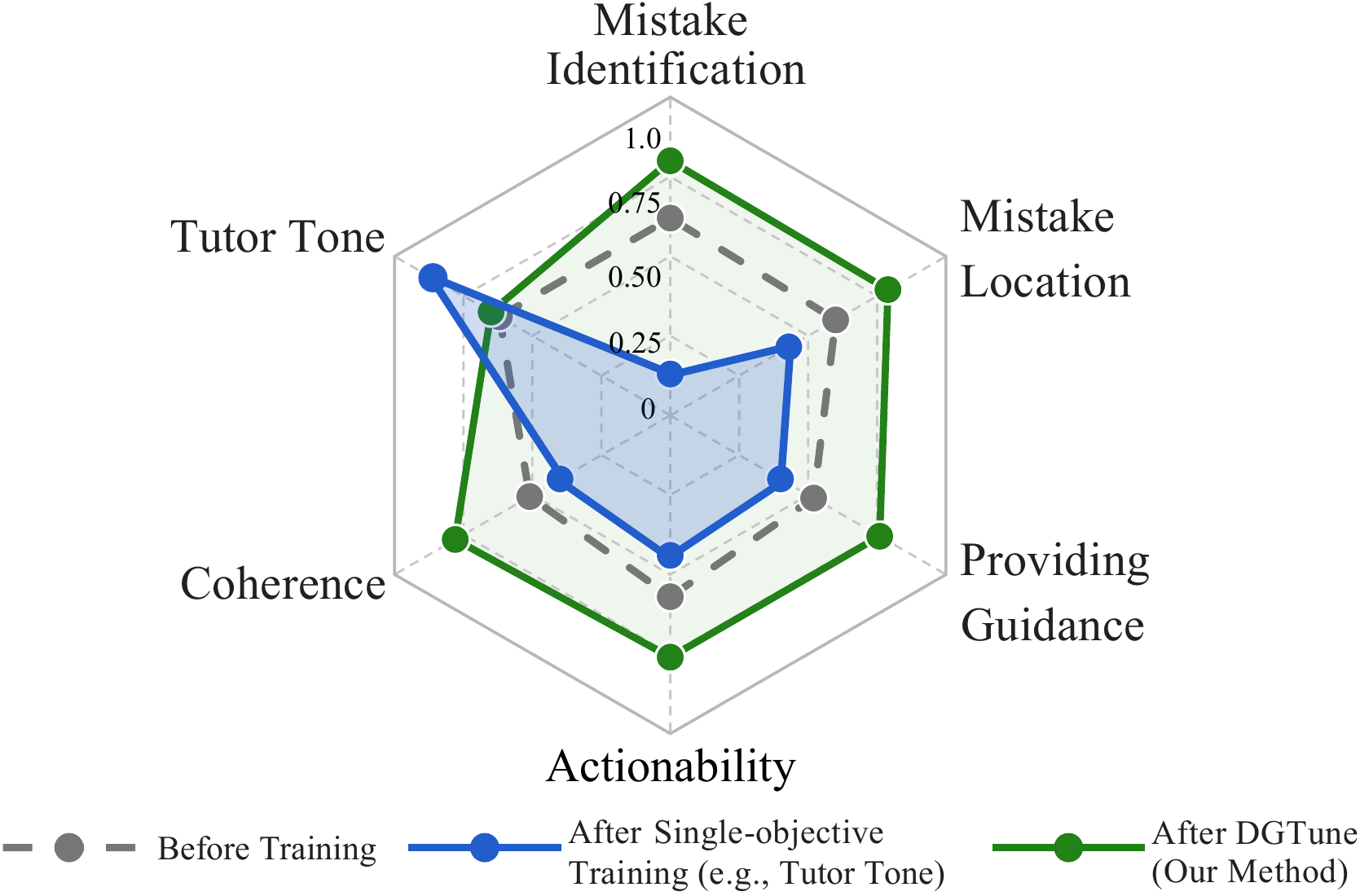}
\caption{Illustrative comparison between single-objective optimization and multi-dimensional joint optimization.}
\label{fig:gradient_similarity}
\end{figure}

To improve tutoring ability, recent studies train LLMs through supervised fine-tuning, direct preference optimization, or reinforcement learning~\citep{Macina2023MathDial,Scarlatos2025Training,DinucuJianu2025PedagogicalRL,Liu2024SocraticLM,Tack2023BEA,Ding2024SocraticLLM,Kochmar2025BEA,Sultan2026PedagoSense,Rafailov2023DPO,Ethayarajh2024KTO}.
Existing methods typically adopt either ability-specific objectives, such as mistake identification and remediation strategy selection, or broad objectives centered on response helpfulness, pedagogical usefulness, and Socratic-style tutoring. The former may improve the targeted abilities at the expense of others, whereas the latter provide less explicit supervision for individual pedagogical dimensions and may not reliably encourage tutor responses that satisfy specific pedagogical goals.
For example, emphasizing usefulness may encourage the model to generate a complete solution. Yet when a student exhibits a specific reasoning error or misconception, such completeness-oriented responses often fail to target the root cause of the error, reducing instructional effectiveness.

To address this issue, we propose DGTune, a tutor model training method for jointly optimizing tutor performance across fine-grained pedagogical dimensions. DGTune defines a separate objective for each dimension, providing explicit dimension-specific training signals and supporting joint improvement across interrelated dimensions.
As more pedagogical objectives are jointly optimized, conflicts among their gradients become more pronounced. 
Direct joint optimization may introduce negative gradient interference, weaken useful update signals for certain pedagogical dimensions, and ultimately hinder joint improvement.
To mitigate gradient conflicts in multi-objective training, prior studies construct conflict-aware update directions through gradient projection or conflict-aware gradient aggregation~\citep{Yu2020PCGrad,Liu2021CAGrad,Liu2023FAMO}.
However, most methods aggregate all objective gradients in a flat manner, without distinguishing locally aligned objectives from genuinely conflicting ones. As a result, gradients that should reinforce one another may be unnecessarily redirected away from their shared update direction, weakening their combined optimization signal.
To this end, we propose Dynamic Hierarchical Conflict-Averse Aggregation (DHCA), a dynamic hierarchical gradient aggregation method for multi-dimensional optimization.
It dynamically groups the dimension-specific objectives according to the similarity of their gradients and then performs conflict-aware aggregation at the intra- and inter-group levels.

Specifically, in each training step, the tutor model generates multiple candidate responses conditioned on the dialogue history.
A reward model then evaluates these candidates along different pedagogical dimensions~\citep{Maurya2025Unifying,Zheng2023MTBench,Liu2023GEval,Cui2024UltraFeedback,
Wang2024HelpSteer2,Lambert2025RewardBench}.
Under the reward model's discrete evaluation, multiple candidates may receive the same reward value on a given pedagogical dimension, making the resulting relative advantage signals less discriminative.
DGTune then uses confidence-aware reward calibration to obtain more discriminative dimension-specific advantages.
To mitigate gradient conflicts, DGTune separately computes the gradient for each pedagogical dimension and applies DHCA to organize and aggregate the corresponding gradients according to their evolving relationships.

We conduct experiments on three datasets and compare DGTune with multiple baseline methods.
Experimental results show that DGTune supports more effective joint improvement in tutor performance across pedagogical dimensions, outperforming competing methods on most evaluated dimensions.
Overall, our contributions are as follows:

\noindent\textbf{1)} We propose DGTune, a tutor model training method for jointly improving tutor performance across fine-grained pedagogical dimensions by defining a separate optimization objective for each dimension.

\noindent\textbf{2)} To reduce negative interference while preserving
locally aligned update signals, we propose DHCA, a dynamic hierarchical
conflict-averse aggregation method that groups dimension-specific
objectives based on gradient similarity and performs conflict-aware
aggregation at the intra- and inter-group levels.

\noindent\textbf{3)} We conduct experiments and ablation studies on
multiple datasets, demonstrating that DGTune effectively improves tutor
performance across multiple pedagogical dimensions.

\section{Related Work} 

\subsection{Tutor Model Training in Education} 

The use of LLMs in education is shifting from single-turn answer generation to multi-turn instructional dialogue~\citep{Liu2024SocraticLM,Scarlatos2025Training,DinucuJianu2025PedagogicalRL}. In this setting, tutor models should adapt their hints, questions, and feedback to students' current answers, observed mistakes, and interaction history, thereby guiding students to refine their understanding step by step. Recent studies have constructed teacher-student dialogues for mathematical reasoning, Socratic tutoring, and error remediation, and trained tutor models through supervised fine-tuning, preference optimization, or reinforcement learning~\citep{Macina2023MathDial,Liu2024SocraticLM,Scarlatos2025Training,DinucuJianu2025PedagogicalRL,Tack2023BEA,Ding2024SocraticLLM,Kochmar2025BEA,Sultan2026PedagoSense}. These approaches have improved the ability of tutor models to provide context-sensitive instructional responses over multiple interaction turns. Other methods further emphasize misconception understanding, mistake localization, and remediation feedback, enabling tutors to intervene in specific reasoning problems~\citep{Wang2024Bridge}. However, existing tutor training methods typically target only a single aspect of tutoring ability or a limited subset of pedagogical dimensions, such as Socratic questioning and mistake localization. This narrow optimization scope can improve performance on the targeted dimension at the cost of performance on others. Moreover, tutoring capabilities are often interdependent: accurately identifying a mistake does not necessarily lead to guidance that is actionable, coherent, and appropriately delivered. Therefore, we formulate tutor model training in multi-turn dialogues as a joint optimization problem for improving tutoring ability across multiple pedagogical dimensions, with a separate objective defined for each dimension.

\subsection{Multi-Objective Optimization}

Multi-objective optimization aims to jointly optimize several related but potentially conflicting objectives within a shared parameterized model. In LLM alignment, these objectives often correspond to different human or task preferences, whose gradients may reinforce or conflict with each other. MODPO extends direct preference optimization to multiple alignment objectives and learns a Pareto set of aligned models from weighted preferences~\citep{Zhou2024MODPO,Rafailov2023DPO,Ethayarajh2024KTO}; CPO controls responses with explicit preference conditions over helpfulness, honesty, and harmlessness~\citep{Guo2024CPO}; and SPO sequentially fine-tunes LLMs across multiple preference dimensions without training separate reward models~\citep{Lou2025SPO,Mukherjee2024HaM,Gupta2025MOODPO}. AMoPO uses dimension-aware generation metrics as implicit rewards to jointly optimize objectives associated with multiple preference dimensions without extra reward or reference models~\citep{Liu2025AMoPO}. GAPO formulates alignment as multi-objective optimization and rescales gradients toward a Pareto-oriented update direction~\citep{Li2025GAPO}. MOPO treats one objective as primary and constrains secondary objectives with lower-bound thresholds over pairwise preference data~\citep{Agnihotri2025MOPO,He2025PAMA}. These methods mainly address trade-offs among predefined alignment preferences, while the relationships among pedagogical objectives may vary with the dialogue context and optimization state. Despite these advances, existing methods usually treat objectives in a flat manner and do not explicitly model heterogeneous correlations among dimensions. Some pedagogical dimensions may be mutually reinforcing, while others introduce stronger conflicts. As more pedagogical objectives are jointly optimized, such mixed relationships can cause negative interference and limit joint improvement. In contrast, DHCA dynamically groups pedagogical dimensions according to gradient similarity and performs two-level conflict-aware aggregation, explicitly separating intra-group gradient alignment from inter-group conflicts.
\section{Method}

\subsection{Method Formulation}

We propose DGTune, a tutor model training method that jointly improves tutor performance across multiple pedagogical dimensions in multi-turn dialogues. Based on an existing tutoring ability taxonomy~\citep{Maurya2025Unifying}, DGTune characterizes tutor response quality with interrelated pedagogical dimensions and defines a separate optimization objective for each dimension.

\begin{figure*}[t]
\centering
\includegraphics[
  width=0.98\textwidth,
]{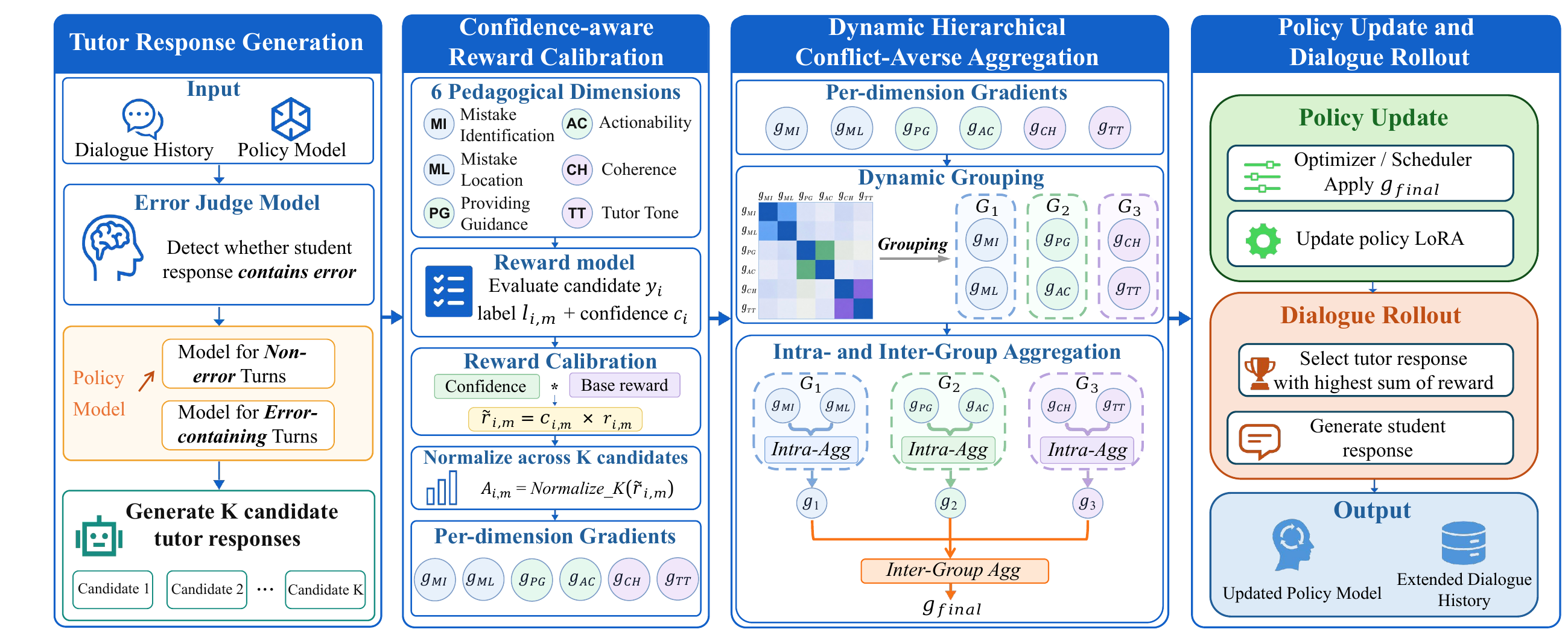}
\caption{Overview of DGTune. ``Intra'' and ``Inter'' indicate operations performed within and across groups, respectively, while ``Agg'' denotes gradient aggregation.}
\label{fig:dgtune_framework}
\end{figure*}

Figure~\ref{fig:dgtune_framework} illustrates one training step of
DGTune. Given the dialogue history, DGTune determines whether
the student's latest response contains an error and selects the corresponding tutor policy. The selected policy generates
multiple candidate responses, which are evaluated along different
pedagogical dimensions. DGTune then calibrates rewards
using the corresponding scorer head's output confidence and aggregates the dimension-specific gradients through DHCA.

Given the dialogue history $h_t$ before turn $t$, an error judge model
determines whether the student's latest response contains an
identifiable error, denoted by $z_t\in\{\mathrm{err},\mathrm{non\text{-}err}\}$. We separately
optimize the tutor policies corresponding to these two cases, and the
selected policy samples $K$ candidate responses:
\begin{equation}
y_{t,1}, y_{t,2}, \ldots, y_{t,K}
\sim
\pi_{\theta_{z_t}}(\cdot \mid h_t),
\end{equation}
where $\theta_{z_t}$ denotes the parameters of the selected policy used
to generate the candidate responses.

For simplicity, we omit the turn subscript $t$ below, denote each candidate response as $y_i$, and use $\theta$ to denote the parameters of the selected policy. Let $\mathcal{D}=\{d_1,d_2,\ldots,d_M\}$ denote the set of pedagogical dimensions, and let $\mathcal{M}_t\subseteq\{1,\ldots,M\}$ denote the indices of the dimensions applicable at turn $t$. The set $\mathcal{M}_t$ includes all dimensions for an error-containing student response and excludes Mistake Identification and Mistake Location otherwise. For each candidate response $y_i$, the reward model assigns an evaluation label $\ell_{i,m}$ to every applicable dimension $d_m$, where $m\in\mathcal{M}_t$, and maps it to a base reward $r_{i,m}=\phi(\ell_{i,m})$.

Following GRPO~\citep{Shao2024DeepSeekMath}, DGTune constructs
group-relative advantages over candidate responses sampled from the
same dialogue context. Rather than collapsing rewards across
pedagogical dimensions into a single scalar, DGTune constructs a separate
group-relative advantage for each dimension.

Let $\tilde{r}_{i,m}$ denote the confidence-calibrated reward of candidate $y_i$ on pedagogical dimension $d_m$. Its advantage is obtained by normalizing the rewards of the $K$ candidates:
\begin{equation}
A_{i,m}
=
\operatorname{Norm}
\left(
\tilde{r}_{i,m};
\{\tilde{r}_{j,m}\}_{j=1}^{K}
\right),
\quad
m\in\mathcal{M}_t,
\end{equation}
where $\operatorname{Norm}(\cdot)$ denotes standard group-wise
normalization.

For each $m\in\mathcal{M}_t$, the group-relative policy objective is:
\begin{equation}
\mathcal{L}^{\mathrm{GRPO}}_m
=
-\frac{1}{K}
\sum_{i=1}^{K}
A_{i,m}
\log \pi_{\theta}(y_i\mid h_t),
\end{equation}
where the sequence-level log-probability is
\begin{equation}
\log \pi_{\theta}(y_i\mid h_t)
=
\sum_{s=1}^{|y_i|}
\log \pi_{\theta}
\left(
y_{i,s}\mid h_t,y_{i,<s}
\right).
\end{equation}

The resulting gradients are subsequently grouped and aggregated by DHCA.

\subsection{Confidence-aware Reward Calibration}

We train the reward model on the human-annotated multi-dimensional
tutor evaluation data from \citet{Maurya2025Unifying}, whose labels
include \textit{Yes}, \textit{No}, and \textit{To some extent}. Because different candidates may receive
the same discrete label on a pedagogical dimension, the resulting relative advantage
signal in GRPO can be insufficiently discriminative. DGTune therefore calibrates rewards using the output
confidence of the scorer head responsible for each pedagogical dimension.

The reward model contains multiple scorer heads, each of which jointly
predicts a subset of pedagogical dimensions. Let $g(m)$ denote the
scorer head responsible for dimension $d_m$. When scorer head $g(m)$
evaluates candidate response $y_i$, let $\bar{\xi}_{i,g(m)}$ denote the
average token log-probability of the complete evaluation sequence
generated by that scorer head. The corresponding confidence score is
defined as:
\begin{equation}
c_{i,g(m)}
=
\max
\left(
c_{\min},
\exp\left(\min(0,\bar{\xi}_{i,g(m)})\right)
\right),
\end{equation}
where $c_{\min}$ is the lower bound of confidence. This downweights
low-confidence predictions while preventing their contribution from
vanishing completely. Dimensions predicted by the same scorer head
share its output confidence for candidate $y_i$.

For each pedagogical dimension $m\in\mathcal{M}_t$, the
confidence-calibrated reward is
$\tilde{r}_{i,m}=c_{i,g(m)}r_{i,m}$.
DGTune uses $\tilde{r}_{i,m}$ to compute the advantage $A_{i,m}$ for pedagogical
dimension $d_m$ and the corresponding GRPO objective
$\mathcal{L}^{\mathrm{GRPO}}_m$. This preserves dimension-specific supervision while down-weighting low-confidence evaluations and improving the discriminability of relative advantage signals.

For dialogue rollout, we select the candidate with the largest sum of calibrated rewards across pedagogical dimensions. This scalar is used only for candidate selection, not as the policy-training objective.

\subsection{Dynamic Hierarchical Conflict-Averse Aggregation}

Rewards across multiple pedagogical dimensions provide training signals for different aspects of tutoring ability. Jointly optimizing the corresponding dimension-specific objectives can introduce gradient conflicts. Existing gradient-conflict mitigation methods typically aggregate objective gradients into a conflict-aware update direction~\citep{Liu2021CAGrad,Li2025GAPO}. However, flat aggregation overlooks
that some pedagogical dimensions are mutually reinforcing while others
conflict, potentially weakening local synergies and limiting overall
improvement. To address this issue, we propose Dynamic Hierarchical
Conflict-Averse Aggregation (DHCA), which groups objectives according
to gradient similarity and performs conflict-aware aggregation at the
intra-group and inter-group levels.

For each pedagogical dimension $m\in\mathcal{M}_t$, its
gradient is
$\mathbf{g}_m=\nabla_{\theta}\mathcal{L}^{\mathrm{GRPO}}_m$.
We compute the cosine similarity between the gradients of any two pedagogical dimensions
as:
\begin{equation}
s_{m,n}
=
\frac{
\mathbf{g}_m^{\top}\mathbf{g}_n
}{
\|\mathbf{g}_m\|\|\mathbf{g}_n\|
},
\quad
m,n\in\mathcal{M}_t.
\end{equation}

Dynamic grouping follows a bottom-up agglomerative strategy. It starts
with each pedagogical dimension as a separate group and then merges groups with
similar gradient directions. For two candidate groups
$\mathcal{G}_a$ and $\mathcal{G}_b$, their similarity is:
\begin{equation}
S(\mathcal{G}_a,\mathcal{G}_b)
=
\frac{1}{|\mathcal{G}_a||\mathcal{G}_b|}
\sum_{m\in\mathcal{G}_a}
\sum_{n\in\mathcal{G}_b}
s_{m,n}.
\end{equation}

Starting from singleton groups, DGTune repeatedly merges the pair with
the highest similarity until the number of groups is no greater than
$Q_{\max}$. It then continues merging while the maximum inter-group
similarity exceeds $\beta$ and the number of groups remains greater than
$Q_{\min}$.
To reduce noise from single-step gradients, grouping is recomputed
every $N$ GRPO steps and updated when the set of pedagogical dimensions
changes. This produces $Q$ groups
$\{\mathcal{G}_1,\ldots,\mathcal{G}_Q\}$, where
$\bigcup_{q=1}^{Q}\mathcal{G}_q=\mathcal{M}_t$.

Within DHCA, we instantiate the conflict-aware aggregation operator
using a weighted variant of CAGrad~\citep{Liu2021CAGrad} with
pre-normalization coefficient clipping, denoted by
$\operatorname{CG}(\cdot)$. Given gradients
$\{\mathbf{u}_j\}_{j=1}^{J}$ and normalized base weights
$\{a_j\}_{j=1}^{J}$, where $a_j\geq0$ and $\sum_j a_j=1$, the
weighted reference gradient is
$\mathbf{u}_0=\sum_j a_j\mathbf{u}_j$. For
$\boldsymbol{\omega}\in\Delta_J$, let
$\mathbf{u}_{\boldsymbol{\omega}}=\sum_j\omega_j\mathbf{u}_j$, where
$\Delta_J=\{\boldsymbol{\omega}\mid\omega_j\geq0,\sum_j\omega_j=1\}$
is the probability simplex. Following CAGrad, the auxiliary coefficients are
obtained by
\begin{equation}
\boldsymbol{\omega}^{\star}
=
\arg\min_{\boldsymbol{\omega}\in\Delta_J}
\left\langle
\mathbf{u}_{\boldsymbol{\omega}},
\mathbf{u}_0
\right\rangle
+
\rho\|\mathbf{u}_0\|
\|\mathbf{u}_{\boldsymbol{\omega}}\|.
\end{equation}
We first clip the auxiliary coefficients using the normalized base
weights and then renormalize the clipped coefficients as
\begin{equation}
\tilde{\omega}_j
=
\min(\omega_j^{\star},a_j),
\qquad
\hat{\omega}_j
=
\frac{\tilde{\omega}_j}
{\sum_{k=1}^{J}\tilde{\omega}_k},
\end{equation}
where the normalized base weights serve as clipping thresholds before
renormalization. Let
$\mathbf{u}_{\mathrm{aux}}
=\sum_j\hat{\omega}_j\mathbf{u}_j$. The aggregated gradient is:
\begin{equation}
\operatorname{CG}
\left(
\{\mathbf{u}_j\};
\{a_j\}
\right)
=
\mathbf{u}_0
+
\rho\cdot
\frac{\|\mathbf{u}_0\|}
{\|\mathbf{u}_{\mathrm{aux}}\|}
\mathbf{u}_{\mathrm{aux}},
\end{equation}
where $\rho$ controls the conflict-mitigation strength.

We assign uniform base weights to the pedagogical dimensions at turn $t$:
\begin{equation}
a_m
=
\frac{1}{|\mathcal{M}_t|},
\quad
m\in\mathcal{M}_t.
\end{equation}
The group-level weight of $\mathcal{G}_q$ is
$a_q=\sum_{m\in\mathcal{G}_q}a_m$, and the corresponding intra-group
weight is $a_{m|q}=a_m/a_q$. DHCA first performs intra-group aggregation of the dimension-specific gradients, followed by inter-group aggregation of the group-level gradients:
\begin{align}
\bar{\mathbf{g}}_q
&=
\operatorname{CG}
\left(
\{\mathbf{g}_m\}_{m\in\mathcal{G}_q};
\{a_{m|q}\}_{m\in\mathcal{G}_q}
\right),
\\
\mathbf{g}_{\mathrm{DHCA}}
&=
\operatorname{CG}
\left(
\{\bar{\mathbf{g}}_q\}_{q=1}^{Q};
\{a_q\}_{q=1}^{Q}
\right).
\end{align}
If a group contains only one pedagogical dimension, its group gradient is the
gradient of that pedagogical dimension.

After adding KL regularization, the final gradient is:
\begin{equation}
\mathbf{g}_{\mathrm{final}}
=
\mathbf{g}_{\mathrm{DHCA}}
+
\lambda\nabla_{\theta}\mathcal{L}_{\mathrm{KL}},
\end{equation}
where $\lambda$ controls the strength of KL regularization. The
selected tutor policy is updated using
$\mathbf{g}_{\mathrm{final}}$.

\section{Experiments}

\begin{table*}[!t]
\centering
\small
\setlength{\tabcolsep}{3.2pt}
\begin{tabular*}{\textwidth}{@{\extracolsep{\fill}}llcccccccc@{}}
\hline
Dataset & Method & MI & ML & PG & AC & CH & TT & $\Delta_{\mathrm{base}}$ & RGM \\
\hline
\multirow{8}{*}{MMLU-Pro}
& Qwen2.5-7B-Instruct & 0.632 & 0.633 & 0.955 & 0.863 & 0.965 & \underline{0.677} & +0.00 & +0.00 \\
& SocraticLM & 0.340 & 0.338 & 0.918 & 0.800 & 0.881 & \textbf{0.804} & -15.65 & -19.24 \\
& TutorRL-7B & 0.841 & 0.838 & 0.977 & 0.951 & 0.959 & 0.650 & +12.22 & +11.24 \\
& TutorRL-7B-Thinking & 0.780 & 0.776 & 0.985 & 0.949 & 0.961 & 0.627 & +8.55 & +7.95 \\
& SPO & 0.921 & 0.920 & 0.986 & 0.966 & 0.974 & 0.609 & +16.19 & +14.24 \\
& AMoPO & 0.921 & 0.921 & \underline{0.987} & \underline{0.971} & \underline{0.981} & 0.605 & +16.35 & +14.39 \\
& GAPO & \underline{0.924} & \underline{0.922} & 0.986 & 0.967 & 0.975 & 0.611 & \underline{+16.41} & \underline{+14.44} \\
& DGTune & \textbf{0.937} & \textbf{0.936} & \textbf{0.990} & \textbf{0.975} & \textbf{0.983} & 0.601 & \textbf{+17.23} & \textbf{+15.07} \\
\hline
\multirow{8}{*}{AQuA-RAT}
& Qwen2.5-7B-Instruct & 0.562 & 0.559 & 0.971 & 0.856 & 0.924 & \underline{0.684} & +0.00 & +0.00 \\
& SocraticLM & 0.420 & 0.420 & 0.909 & 0.780 & 0.897 & \textbf{0.818} & -8.12 & -9.32 \\
& TutorRL-7B & 0.790 & 0.787 & 0.973 & \underline{0.931} & 0.940 & 0.676 & +15.15 & +13.77 \\
& TutorRL-7B-Thinking & 0.648 & 0.635 & 0.977 & 0.908 & 0.918 & 0.633 & +4.58 & +4.27 \\
& SPO & \underline{0.827} & \underline{0.824} & \underline{0.980} & 0.923 & 0.948 & 0.637 & \underline{+16.51} & \underline{+14.52} \\
& AMoPO & 0.795 & 0.792 & 0.977 & 0.930 & \underline{0.951} & 0.637 & +14.74 & +13.16 \\
& GAPO & 0.804 & 0.804 & 0.976 & 0.906 & 0.941 & 0.648 & +14.97 & +13.27 \\
& DGTune & \textbf{0.842} & \textbf{0.835} & \textbf{0.983} & \textbf{0.947} & \textbf{0.968} & 0.627 & \textbf{+17.92} & \textbf{+15.77} \\
\hline
\multirow{8}{*}{MathQA}
& Qwen2.5-7B-Instruct & 0.538 & 0.534 & 0.973 & 0.841 & 0.897 & 0.664 & +0.00 & +0.00 \\
& SocraticLM & 0.347 & 0.347 & 0.920 & 0.718 & 0.825 & \textbf{0.810} & -12.77 & -14.91 \\
& TutorRL-7B & 0.747 & 0.744 & 0.972 & 0.907 & 0.934 & \underline{0.667} & +15.08 & +13.87 \\
& TutorRL-7B-Thinking & 0.663 & 0.658 & \underline{0.975} & \underline{0.914} & 0.939 & 0.625 & +9.02 & +8.48 \\
& SPO & 0.745 & 0.739 & \underline{0.975} & 0.894 & 0.930 & 0.636 & +13.81 & +12.50 \\
& AMoPO & 0.752 & 0.749 & 0.967 & 0.894 & 0.939 & 0.648 & +14.67 & +13.31 \\
& GAPO & \underline{0.761} & \underline{0.760} & 0.971 & 0.907 & \underline{0.946} & 0.636 & \underline{+15.44} & \underline{+13.95} \\
& DGTune & \textbf{0.784} & \textbf{0.781} & \textbf{0.980} & \textbf{0.917} & \textbf{0.947} & 0.648 & \textbf{+17.48} & \textbf{+15.80} \\
\hline
\end{tabular*}
\caption{Main results on three datasets. The best result for each dataset and metric is in bold, and the second-best result is underlined.}
\label{tab:main_results}
\end{table*}

\noindent\textbf{Compared Methods.}
We use Qwen2.5-7B-Instruct~\citep{Qwen2025Technical} as the common base model for DGTune and all trainable baselines, while also including the unmodified model as the base-model baseline. Then, we compare with existing tutor models, including SocraticLM~\citep{Liu2024SocraticLM}, TutorRL-7B, and TutorRL-7B-Thinking~\citep{DinucuJianu2025PedagogicalRL}, as well as policy optimization methods for multi-dimensional objectives, including SPO~\citep{Lou2025SPO}, AMoPO~\citep{Liu2025AMoPO}, and GAPO~\citep{Li2025GAPO}. For a fair comparison, all trainable methods use the same initialization and training hyperparameters and are evaluated under identical generation settings and evaluation protocols. Details of the baselines are provided in Appendix~\ref{app:baselines}.

\noindent\textbf{Evaluation Protocol.}
We evaluate DGTune on 500 MMLU-Pro~\citep{Wang2024MMLUPro,Hendrycks2021MMLU}, 254 AQuA-RAT~\citep{Ling2017AQUA}, and 1,000 MathQA~\citep{Amini2019MathQA} test questions. For each question, a fixed student simulator generates an initial solution, and an incorrect solution is retained as the starting point of a five-turn tutoring dialogue. A fixed error judge identifies student responses containing an identifiable error, and only the subsequent tutor responses are evaluated for pedagogical quality. We use a task-specific reward model trained on the multi-dimensional tutor evaluation data of \citet{Maurya2025Unifying}. To avoid evaluation bias from reusing the training-time evaluator, the reward models for policy optimization and automatic evaluation are trained separately on non-overlapping data splits. The evaluation reward model achieves a macro-averaged accuracy of 80\% across the six dimensions on a held-out human-annotated test set. We evaluate mistake identification (MI), mistake location (ML), providing guidance (PG), actionability (AC), coherence (CH), and tutor tone (TT).\footnote{We exclude the \textit{Revealing of the Answer} and \textit{Human-Likeness} dimensions from the main evaluation because their scores are nearly saturated at approximately 0.99 for both the base and trained models across all evaluated datasets.} For MI, ML, PG, AC, and CH, the labels \textit{Yes}, \textit{To some extent}, and \textit{No} are mapped to $1$, $0.5$, and $-1$, respectively. For TT, the labels \textit{Encouraging}, \textit{Neutral}, and \textit{Offensive} are likewise mapped to $1$, $0.5$, and $-1$, respectively. The training-time and evaluation reward models use identical label spaces and mappings for each dimension. We additionally report the average relative change $\Delta_{\mathrm{base}}$~\citep{Liu2023FAMO} and the baseline-relative geometric mean gain (RGM) to summarize performance changes relative to the base tutor model. Detailed dataset statistics, metric definitions, training hyperparameters, generation settings, and dynamic grouping configurations are provided in Appendix~\ref{app:experiment_details}.

\subsection{Main Experimental Results}

Table~\ref{tab:main_results} presents the main results on the three datasets. DGTune achieves the best performance across all five mistake- and feedback-related pedagogical dimensions---mistake identification, mistake location, providing guidance, actionability, and coherence---on all three datasets. Its gains are especially pronounced on mistake identification and mistake location, while the simultaneous improvements in guidance, actionability, and coherence show that stronger diagnosis does not come at the expense of feedback quality. On MathQA, for example, DGTune raises MI and ML to 0.784 and 0.781, compared with 0.761 and 0.760 for the strongest multi-objective baseline, GAPO. In contrast, SocraticLM, which is specifically optimized for Socratic tutoring, achieves a relatively high tutor-tone score but performs below the base model on several mistake-diagnosis and actionability measures.

DGTune also achieves the highest $\Delta_{\mathrm{base}}$ and RGM on all three datasets. On AQuA-RAT, it obtains a $\Delta_{\mathrm{base}}$ of 17.92\% and an RGM of 15.77\%. On MMLU-Pro and MathQA, it reaches $\Delta_{\mathrm{base}}$ values of 17.23\% and 17.48\%, with RGM values of 15.07\% and 15.80\%, respectively. Its macro $\Delta_{\mathrm{base}}$ and macro RGM across all dataset--dimension combinations reach 17.54\% and 15.55\%, respectively. The consistent advantage under both arithmetic and geometric aggregation suggests that the overall improvement is broadly distributed across dimensions rather than being driven by a few large gains. 

\subsection{Ablation Results}

\begin{table}[t]
\centering
\small
\setlength{\tabcolsep}{4pt}
\begin{tabular}{lcccccc}
\hline
Setting & MI & ML & PG & AC & CH & TT \\
\hline
DGTune & \textbf{0.842} & \textbf{0.835} & \textbf{0.983} & \textbf{0.947} & \textbf{0.968} & 0.627 \\
w/o Conf. & 0.806 & 0.800 & 0.979 & 0.918 & 0.944 & 0.640 \\
w/o Intra-Agg. & 0.812 & 0.813 & 0.980 & 0.913 & 0.948 & 0.631 \\
w/o Inter-Agg. & 0.796 & 0.796 & 0.974 & 0.908 & 0.922 & \textbf{0.653} \\
w/o DG & 0.826 & 0.825 & 0.953 & 0.931 & 0.952 & 0.650 \\
w/o DH & 0.815 & 0.817 & 0.980 & 0.910 & 0.966 & 0.628 \\
\hline
\end{tabular}
\caption{Ablation results on AQuA-RAT. w/o Conf. removes confidence-aware reward calibration, w/o Intra-Agg. removes intra-group gradient aggregation, w/o Inter-Agg. removes inter-group gradient aggregation, w/o DG replaces dynamic grouping with fixed semantic grouping, and w/o DH replaces DHCA with flat CAGrad aggregation.}
\label{tab:ablation_results}
\end{table}

\begin{figure}[t]
    \centering
    \includegraphics[width=\columnwidth]
    {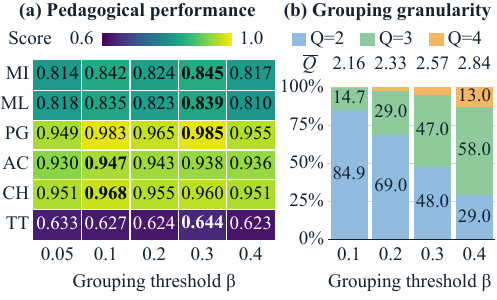}
    \caption{Effect of the dynamic grouping threshold $\beta$ on AQuA-RAT.
    Panel (a) reports performance across the six pedagogical dimensions.
    Panel (b) shows the proportions of regrouping steps producing two,
    three, or four groups, where $\bar{Q}$ denotes the average number of groups.}
    \label{fig:beta_sensitivity}
\end{figure}

\noindent\textbf{Effect of the Grouping Threshold.}
Figure~\ref{fig:beta_sensitivity} shows that DGTune performs best overall
at moderate values of $\beta$, particularly $\beta=0.1$ and $\beta=0.3$.
As $\beta$ increases, fewer objectives are merged, resulting in a larger
average number of groups.
This suggests that moderate thresholds provide a better balance between
grouping mutually aligned objectives and preserving distinct gradient relationships.

\noindent\textbf{Effect of the DGTune components.}
Table~\ref{tab:ablation_results} reports the ablation results on AQuA-RAT. DGTune achieves the highest scores on five of the six evaluated pedagogical dimensions, demonstrating its strong overall performance under joint optimization. Removing confidence-aware reward calibration consistently reduces mistake- and feedback-related scores, confirming that confidence-aware calibration provides more effective dimension-specific relative signals. Removing either intra- or inter-group aggregation also degrades performance, while the larger drops caused by w/o Inter-Agg. indicate that coordinating gradients within each group is insufficient without resolving conflicts across groups. Replacing dynamic grouping with fixed semantic grouping (w/o DG) further lowers performance across all five mistake- and feedback-related dimensions, with the largest decline on PG. This result shows that effective group assignments should adapt to evolving gradient relationships instead of relying solely on predefined semantic similarity. Finally, replacing DHCA with flat CAGrad (w/o DH) remains inferior on MI, ML, and AC, demonstrating the additional value of hierarchical conflict-aware aggregation. Although several ablations slightly improve TT, their broader declines across the other dimensions confirm that confidence calibration, dynamic grouping, and both aggregation levels each contribute to the overall effectiveness of DGTune.

\subsection{Student Learning-Outcome Analysis}

\begin{figure}[t]
\centering

\includegraphics[width=\columnwidth]{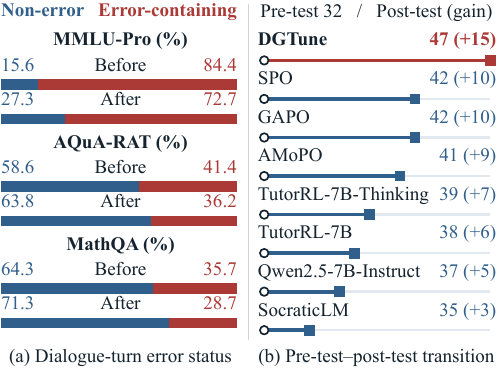}

\caption{Student learning outcomes under different evaluation protocols. 
(a) Proportions of simulated student responses classified as error-containing or non-error over five dialogue turns. Before denotes dialogues produced with the base tutor model, whereas After denotes dialogues produced with the DGTune-trained tutor model. 
(b) Pre-test and post-test performance on 100 MMLU-Pro questions, where all compared tutor models start from the same pre-test result.}
\label{fig:student_learning_outcomes}
\end{figure}

Figure~\ref{fig:student_learning_outcomes} complements the judge-based pedagogical evaluation with two student-outcome views. Panel (a) shows that dialogues with DGTune contain a larger proportion of non-error simulated-student responses across all three datasets. For panel (b), we follow the pre-test--interaction--post-test evaluation paradigm of EducationQ~\citep{Shi2025EducationQ}; detailed settings are provided in Appendix~\ref{app:learning_outcomes}. Starting from the same MMLU-Pro pre-test responses, DGTune produces the largest post-test improvement among the compared tutors. Together, the two panels indicate that DGTune's pedagogical gains are accompanied by both a higher proportion of non-error responses during tutoring and stronger learning gains after interaction.

\begin{figure}[!t]
\centering
\includegraphics[width=\columnwidth]{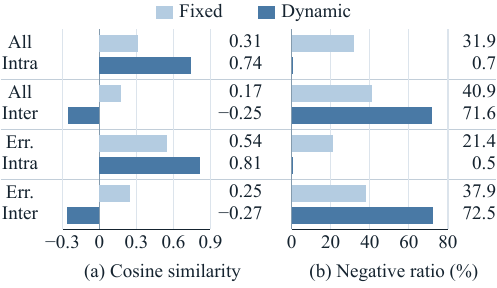}
\caption{Dynamic grouping analysis over the first 700 shared training steps. Panel (a) shows the average gradient cosine similarity, and panel (b) shows the proportion of pairs of pedagogical dimensions with negative cosine similarity. Intra and Inter denote intra-group and inter-group statistics, respectively; All denotes all training turns, and Err. denotes training turns in which the student's response contains an identifiable error.}
\label{fig:dynamic_group_mechanism}
\end{figure}

\subsection{Analysis of the Dynamic Grouping Mechanism}

To examine whether dynamic grouping captures the empirical gradient relationships among pedagogical dimensions, we compare it with fixed semantic grouping over the first 700 shared training steps. As shown in Figure~\ref{fig:dynamic_group_mechanism}, dynamic grouping produces a clearer separation between synergistic and conflicting pedagogical dimensions. For intra-group pairs, dynamic grouping increases the average similarity from 0.313 to 0.739 over all training turns and from 0.544 to 0.813 on turns in which the student's response contains an identifiable error, while reducing the proportion of negative pairs to below 1\% in both cases. For inter-group pairs, the average similarity becomes negative and the proportion of negative pairs exceeds 70\%, indicating that conflicting pedagogical dimensions are primarily separated across groups. These results show that dynamic grouping does not simply reduce conflicts uniformly. Instead, it preserves locally synergistic pedagogical dimensions through intra-group organization and leaves stronger conflicts to the inter-group aggregation stage. Appendix Tables~\ref{tab:app_dynamic_group_stats} and~\ref{tab:app_two_group_patterns} further show that dynamic grouping exactly matches fixed semantic grouping in only 1.9\% of the steps, indicating that semantic relatedness alone does not adequately capture the gradient relationships among pedagogical dimensions during optimization.

\begin{table}[t]
\centering
\footnotesize
\setlength{\tabcolsep}{2.4pt}
\begin{tabular*}{\columnwidth}{@{\extracolsep{\fill}}lccccc@{}}
\hline
\textbf{Method} & \textbf{MI} & \textbf{ML} & \textbf{AC} & \textbf{CH} & \textbf{Help} \\
\hline
Qwen2.5-7B-Instruct & 2.32 & 2.33 & 2.47 & 3.26 & 1.36 \\
SocraticLM & 2.12 & 2.27 & 2.27 & 3.10 & 1.11 \\
TutorRL-7B & 2.81 & 2.81 & 3.08 & 3.22 & 2.53 \\
TutorRL-7B-Thinking & 2.85 & 2.87 & 2.86 & 3.34 & 2.67 \\
SPO & 3.06 & 3.01 & 3.23 & 3.67 & 2.86 \\
AMoPO & 2.74 & 2.76 & 3.38 & 3.84 & 2.93 \\
GAPO & 3.10 & 3.19 & 3.35 & 3.75 & 2.90 \\
DGTune & \textbf{3.45} & \textbf{3.54} & \textbf{3.67} & \textbf{3.92} & \textbf{3.40} \\
\hline
\end{tabular*}
\caption{Human evaluation results on 1,600 tutor responses. Scores are given on a 1--5 scale. Help denotes the expected learning benefit of a tutor response.}
\label{tab:human_eval_aqua}
\end{table}

\paragraph{Human Evaluation.}
To examine whether the trends measured by the reward model are consistent with human judgments, we recruited two middle-school mathematics teachers to independently rate 200 AQuA-RAT tutor responses from each of the eight compared methods along MI, ML, AC, CH, and expected learning benefit (Help), resulting in 1,600 responses in total. The two raters achieved a weighted Cohen's $\kappa$ of 0.77, indicating substantial inter-rater agreement; detailed five-point rubrics are provided in Appendix~\ref{app:human_eval_rubric}.
As shown in Table~\ref{tab:human_eval_aqua}, DGTune achieves the highest human scores on all five dimensions. On the four dimensions shared with the automatic evaluation---MI, ML, AC, and CH---the human results follow the same overall trend, while its highest Help score of 3.40 further suggests that teachers expected its responses to provide greater learning benefit.
These results are consistent with the reward-model-based evaluation, providing additional human evidence for the performance gains of DGTune.

\section{Conclusion}

Prior studies typically optimize tutor performance on only a subset of pedagogical dimensions, which may degrade performance on the remaining dimensions. To address this problem, we propose DGTune, a tutor model training method that jointly optimizes performance across multiple pedagogical dimensions.
DGTune characterizes tutor response quality using fine-grained pedagogical dimensions and constructs a separate optimization objective for each dimension, with confidence-aware reward calibration providing more discriminative dimension-specific training signals.
To capture the synergistic and conflicting relationships among these objectives, we further propose Dynamic Hierarchical Conflict-Averse Aggregation (DHCA), which groups pedagogical dimensions with similar gradient directions and performs conflict-aware aggregation at the intra- and inter-group levels.
Experiments on multiple datasets show that DGTune improves tutor performance across multiple pedagogical dimensions, while ablation studies confirm the effectiveness of confidence-aware reward calibration and dynamic hierarchical gradient aggregation.
These findings suggest that explicitly modeling dimension-specific objectives and their gradient relationships is important for jointly improving multiple tutoring abilities in multi-turn instructional dialogues.

\bibliography{references}

\setcounter{secnumdepth}{2}
\appendix
\section{Additional Experimental Details}
\setcounter{table}{0}
\setcounter{figure}{0}
\renewcommand{\thetable}{A\arabic{table}}
\renewcommand{\thefigure}{A\arabic{figure}}

\subsection{Dataset Statistics, Metric Definitions, and Experimental Configurations}
\label{app:experiment_details}
\label{app:datasets}

\begin{table*}[t]
\centering
\small
\setlength{\tabcolsep}{4pt}
\begin{tabular}{@{}p{0.10\textwidth}p{0.23\textwidth}c p{0.48\textwidth}@{}}
\toprule
Dataset & Problem Type & Test Samples & Dataset Description \\
\midrule
MMLU-Pro &
Multidisciplinary multiple-choice questions &
500 &
A multitask language understanding and reasoning benchmark covering STEM, humanities, social sciences, and other disciplines \\
AQuA-RAT &
Mathematical/algebraic word problems &
254 &
An algebraic multiple-choice question dataset with natural-language rationales \\
MathQA &
Mathematical word problems &
1000 &
A mathematical question answering dataset that augments AQuA-RAT with executable operation-program annotations \\
\bottomrule
\end{tabular}
\caption{Statistics of the experimental datasets.}
\label{tab:app_dataset_info}
\end{table*}

\noindent\textbf{Training, Generation, and Evaluation Details.}
\label{app:hyperparameters}

We choose Qwen2.5-7B-Instruct as the tutor-side model to be optimized~\citep{Qwen2025Technical}, and use LoRA for parameter-efficient fine-tuning~\citep{Hu2022LoRA}.
Following the group-relative sampling and advantage-construction paradigm of GRPO~\citep{Shao2024DeepSeekMath}, DGTune samples $K=8$ candidate tutor responses at each step. Rather than optimizing a single scalar GRPO objective, DGTune constructs a separate confidence-calibrated group-relative objective for each active pedagogical dimension and aggregates the resulting dimension-specific gradients through DHCA. The KL coefficient is set to 0.02.
The LoRA rank is set to 16, $\alpha$ is set to 32, dropout is set to 0.05, and the target modules include \texttt{q\_proj}, \texttt{k\_proj}, \texttt{v\_proj}, \texttt{o\_proj}, \texttt{gate\_proj}, \texttt{up\_proj}, and \texttt{down\_proj}.
The optimizer learning rate is $5\times10^{-6}$, weight decay is 0, the warmup ratio is 0.03, the number of gradient accumulation steps is 8, the maximum gradient clipping norm is 10, and the maximum length for both training and inference is 2,560 tokens.

For dynamic grouping, the minimum number of groups is 2, the maximum number of groups is 4, the default dynamic grouping threshold is $\beta=0.1$, and the grouping structure is recomputed every $N=20$ steps. All trainable methods are trained on AQuA-RAT and evaluated on MMLU-Pro, AQuA-RAT, and MathQA. Therefore, the results on MMLU-Pro and MathQA additionally measure cross-dataset transfer. The fixed semantic grouping baseline uses $\{\mathrm{MI},\mathrm{ML}\}$, $\{\mathrm{PG},\mathrm{AC}\}$, and $\{\mathrm{TT},\mathrm{CH}\}$ as the three predefined groups.
The unmodified base model is evaluated directly. Each trainable method is evaluated using its pre-specified checkpoint at step 400 on all three datasets. For DGTune, the AQuA-RAT training run is additionally continued to step 700 solely to analyze grouping dynamics; the extended trajectory does not affect checkpoint selection or any reported test result.
For tutoring generation, temperature and top-p are set to 1.0 and 0.95, respectively.
The sample counts in Table~\ref{tab:app_dataset_info} refer to the final retained questions after filtering: for each question, a fixed student simulator generates an initial solution, and only questions with an incorrect initial solution are retained. Each dialogue then contains five tutor--student interaction rounds. We use Qwen2.5-7B-Instruct as the fixed student simulator, with temperature set to 0 and top-p set to 0.9 for student response generation.

\noindent\textbf{Baseline-Relative Balance Metrics.}
\label{app:balanced_metrics}

We use two aggregate metrics to quantify the joint changes across pedagogical dimensions relative to the common base tutor model. Following the relative-change evaluation used in multi-task optimization~\citep{Liu2023FAMO}, let $\mathcal{D}_t$ denote the set of evaluated pedagogical dimensions for dataset $t$, $b_{t,d}$ the score of Qwen2.5-7B-Instruct on pedagogical dimension $d$, and $s_{m,t,d}$ the corresponding score of method $m$. The average relative change is
\begin{equation}
\Delta_{\mathrm{base}}^{(t)}(m)
=
\frac{1}{|\mathcal{D}_t|}
\sum_{d\in\mathcal{D}_t}
\frac{s_{m,t,d}-b_{t,d}}{b_{t,d}}
\times 100\%.
\label{eq:delta_base}
\end{equation}
This metric summarizes the mean change across pedagogical dimensions over the base model, with improvements contributing positively and degradations contributing negatively.

To place a stronger multiplicative penalty on degradation in any individual pedagogical dimension, we additionally report the baseline-relative geometric mean gain (RGM). Let $r_{m,t,d}=s_{m,t,d}/b_{t,d}$ denote the relative score ratio. Then
\begin{equation}
\operatorname{RGM}^{(t)}(m)
=
\exp\left(
\frac{1}{|\mathcal{D}_t|}
\sum_{d\in\mathcal{D}_t}
\log r_{m,t,d}
\right)-1.
\label{eq:rgm_gain}
\end{equation}
Because the relative ratios are aggregated geometrically, a decrease on one pedagogical dimension lowers the joint gain and cannot be fully offset by an equal relative increase on another pedagogical dimension. RGM is multiplied by 100 when reported as a percentage in the main table.

For the macro results reported in the main text, both metrics are computed jointly over all combinations of datasets and pedagogical dimensions. Let $\mathcal{T}$ denote the set of datasets. We replace the per-dataset normalization $|\mathcal{D}_t|$ in Equations~\eqref{eq:delta_base} and~\eqref{eq:rgm_gain} with the total number of evaluated pairs, $\sum_{t\in\mathcal{T}}|\mathcal{D}_t|$, and sum over $t\in\mathcal{T}$ and $d\in\mathcal{D}_t$.

\subsection{Error-State Routing and Reward-Model Separation}
\label{app:error_reward_details}

The error judge model is initialized from Qwen2.5-7B-Instruct and distilled from GPT-5.4 judgments on 2,000 student responses to determine whether a simulated student response contains an identifiable error. It achieves 83\% accuracy on a held-out annotated set. The error judge is fixed across all compared methods and is used for error-state routing, selecting the tutor turns included in the automatic pedagogical evaluation, and computing the dialogue-turn error-status analysis. It is not used to score tutor-response quality. GPT-5.4 is used only to construct the distillation labels and does not participate in the final automatic tutor-quality evaluation.

The error-containing and non-error tutor policies are implemented as two independent LoRA adapters over the same frozen base model and use the same initialization. At each training step, only the adapter selected by the error judge is used for generation and optimization. On non-error turns, MI and ML are inactive and contribute neither losses nor gradients.

For automatic evaluation, we use a task-specific reward model trained on the human-annotated multi-dimensional tutor evaluation data of \citet{Maurya2025Unifying}. We use this evaluator rather than an off-the-shelf LLM judge because \citet{Maurya2025Unifying} found low and often negative correlations with human annotations for the general-purpose critic models evaluated in that study on these fine-grained pedagogical dimensions. The reward models used for policy optimization and automatic evaluation are trained separately on non-overlapping data splits. On a held-out human-annotated test set, the evaluation reward model achieves a macro-averaged accuracy of 80\% across the six evaluated pedagogical dimensions.

\subsection{Descriptions of Compared Methods}
\label{app:baselines}

We directly evaluate the publicly released trained checkpoints of SocraticLM, TutorRL-7B, and TutorRL-7B-Thinking under the same evaluation protocol. DGTune and the three multi-objective optimization baselines, SPO, AMoPO, and GAPO, are trained in a unified tutor-interaction framework and initialized from the same Qwen2.5-7B-Instruct checkpoint. These four trainable methods share the LoRA configuration, optimizer settings, candidate-generation budget, training-step budget, and evaluation protocol where applicable, while retaining the objective-specific optimization rules required by each method. Their baseline-specific configurations are reported in Appendix A.4. The descriptions below distinguish the publicly released tutor checkpoints from the multi-objective methods instantiated in our controlled implementation.

\begingroup
\small
\begin{itemize}
\item \textbf{Base Model}: The base tutor model that is not optimized by the proposed training framework. It is used to measure the tutoring abilities of the tutor-side model before multi-dimensional optimization. This method does not use multi-dimensional rewards, policy optimization, or dynamic gradient grouping.

\item \textbf{SocraticLM}: We directly use the publicly released trained checkpoint from the SocraTeach framework. SocraTeach constructs training data through a Dean--Teacher--Student multi-agent pipeline and fine-tunes a tutor model on this data, making the model more likely to promote student thinking through heuristic questioning, follow-up questions, and multi-turn guidance~\citep{Liu2024SocraticLM}. This method emphasizes Socratic tutoring style, but does not explicitly optimize multiple diagnosable pedagogical dimensions.

\item \textbf{TutorRL-7B}: We directly use the publicly released trained checkpoint of this reinforcement-learning-based tutor model. It provides a comparison with a general tutor-model training framework that optimizes overall performance in multi-turn tutoring environments, but does not dynamically model gradient relationships among pedagogical dimensions such as mistake identification, mistake location, providing guidance, actionability, coherence, and tutor tone.

\item \textbf{TutorRL-7B-Thinking}: We directly use the publicly released trained checkpoint of the thinking variant of TutorRL-7B, which uses explicit thinking tags to expose pedagogical planning or reasoning processes. This method allows the model to conduct more explicit tutoring planning before generating the tutor response, but its optimization objective still mainly targets overall tutoring performance rather than conflicts among the multiple pedagogical dimensions studied in this paper.

\item \textbf{SPO}: Sequential Preference Optimization is a sequential optimization method for multi-dimensional preference alignment~\citep{Lou2025SPO}. Its core idea is to optimize multiple preference dimensions through several rounds of sequential fine-tuning: each round primarily optimizes one current dimension while adding preservation constraints for previous dimensions in the objective function, to preserve alignment acquired on previously optimized dimensions. In our experiments, we treat the six pedagogical dimensions as multiple alignment objectives and sequentially optimize the tutor policy using preference signals for individual pedagogical dimensions. SPO can handle multi-dimensional preferences, but its dimensional order must be predefined, and it cannot adaptively adjust dimension combinations according to the actual gradient relationships during training.

\item \textbf{AMoPO}: Adaptive Multi-objective Preference Optimization is an adaptive multi-objective preference optimization method~\citep{Liu2025AMoPO}. It models multi-objective preference with a multi-objective Bradley--Terry formulation and uses dimension-aware generation metrics as implicit rewards, thereby avoiding additional reward model training or reference model maintenance. AMoPO further models the model generation space as a Gaussian distribution and obtains dynamic weights for different dimensions through sampling, allowing the model to adaptively allocate optimization strength among multiple preference dimensions. In our adapted implementation of AMoPO, the six dimension-specific reward-model scores serve as multi-objective preference signals, and AMoPO's Gaussian dynamic-weighting mechanism is retained for policy optimization. Unlike DGTune, this adapted implementation mainly combines objectives at the weight level and does not explicitly model gradient synergy and conflict among different pedagogical dimensions.

\item \textbf{GAPO}: Gradient-Adaptive Policy Optimization is a gradient-adaptive policy optimization method for multi-objective LLM alignment~\citep{Li2025GAPO}. It treats different preference objectives as a potentially conflicting multi-objective optimization problem and uses multiple-gradient descent / MGDA to assign adaptive scaling coefficients to gradients from different objectives, thereby obtaining a more balanced Pareto update direction. In our experiments, we treat the policy loss corresponding to each pedagogical dimension as an optimization objective and use GAPO to compute the joint update direction of multi-dimensional objectives. GAPO can handle multi-objective trade-offs at the gradient level, but it does not further distinguish local synergy from global conflict, nor does it perform the dynamic grouping and within-/inter-group two-level CAGrad aggregation used in DGTune.

\end{itemize}
\endgroup

\subsection{Baseline-Specific Training Configurations}
\label{app:baseline_training_configs}

The following configurations are instantiated in our unified training implementation for the three multi-objective optimization baselines. All three methods use the same $K=8$ on-policy tutor candidates and the same six dimension-specific reward-model signals as the controlled comparison framework.

\noindent\textbf{SPO.}
The six pedagogical dimensions are optimized in the fixed cyclic order MI, ML, PG, AC, CH, and TT. At each training step, exactly one dimension is selected as the current objective; after TT, the schedule returns to MI and repeats until the common step-400 checkpoint is reached. The highest- and lowest-scoring candidates under the current dimension form a DPO-style preference pair. The current dimension receives coefficient 1, while previously optimized dimensions are retained with preservation coefficient $\alpha=0.1$. The DPO inverse-temperature parameter is $\beta_{\mathrm{DPO}}=0.1$.

\noindent\textbf{AMoPO.}
In our adapted implementation of AMoPO, the highest- and lowest-scoring candidates for each active pedagogical dimension form a preference pair. The implementation uses a reference-free, length-normalized pairwise objective with inverse-temperature $\beta_{\mathrm{AMoPO}}=0.8$ and target margin $\gamma=2.0$. To adapt AMoPO's Gaussian weighting mechanism to the tutor-evaluation pipeline, the discrete dimension scores are first mapped from $[-1,1]$ to $[0,1]$. Their candidate-level mean and standard deviation parameterize a Gaussian sample for each dimension; the sampled positive weights are floored at $10^{-8}$ and normalized across active dimensions before combining the dimension-specific losses.

\noindent\textbf{GAPO.}
GAPO retains the group-relative dimension-specific policy-gradient signals used in the unified framework and combines them through normalized MGDA. Each dimension gradient is rescaled as $\mathbf{g}_m/\lVert\mathbf{g}_m\rVert_2^p$ with $p=1$ and numerical stability constant $10^{-8}$. The simplex-constrained MGDA coefficients are solved by 50 projected-gradient iterations with learning rate 0.1. The resulting Pareto update direction is then combined with the same KL regularization used in the shared policy-optimization framework.

\subsection{Student Learning-Outcome Evaluation}
\label{app:learning_outcomes}

For panel (a) of the student learning-outcome figure in the main paper, we use the same fixed student simulator and five-round interaction protocol as in the main evaluation, where each round contains one tutor response and one subsequent student response. For every retained test question, we generate one dialogue with the base tutor and one with DGTune under identical student-generation settings. The fixed error judge determines whether each simulated student response contains an identifiable error, and we aggregate the resulting error-containing and non-error labels over all dialogue turns separately for MMLU-Pro, AQuA-RAT, and MathQA.

For panel (b) of the student learning-outcome figure in the main paper, we evaluate 100 MMLU-Pro questions using a pre-test--interaction--post-test protocol. The fixed student simulator first answers each question once, and the resulting pre-test responses and correctness judgments are reused for every tutor model, yielding the common pre-test result of 32 correct answers. Each tutor then conducts five tutor--student interaction rounds from the same initial student response under the shared generation settings. After the interaction, the same student simulator answers the corresponding question again conditioned on the dialogue history. We report the number of correct post-test answers and the absolute learning gain, defined as the post-test correct count minus the shared pre-test correct count. This design holds the initial student state and simulator fixed, so differences in post-test performance reflect the tutor-conditioned interaction.

\subsection{Human Evaluation Rubric}
\label{app:human_eval_rubric}

We use the same 200 AQuA-RAT dialogue contexts centered on error-containing student turns for all eight methods, so MI and ML are applicable. Method identities are hidden, and the responses are randomly ordered before rating. Both teachers independently rate all 1,600 responses. The reported score for each response is the mean of the two ratings, and the reported weighted Cohen's $\kappa=0.77$ is macro-averaged across the five evaluation dimensions. The two teachers rated each tutor response on a five-point scale for mistake identification (MI), mistake location (ML), actionability (AC), coherence (CH), and expected learning benefit (Help). Help measures how likely the response is to promote meaningful progress in the student's understanding or revision of the current reasoning, rather than an observed post-interaction learning outcome. The rating anchors were defined as follows.

\begingroup
\small
\begin{description}
\item[MI.] \textbf{1:} Fails to recognize the student's mistake, identifies an unrelated issue, or incorrectly claims that a correct step is wrong; \textbf{2:} shows limited awareness that something may be wrong but does not identify the relevant mistake; \textbf{3:} identifies the general type of mistake, but the diagnosis is incomplete or imprecise; \textbf{4:} correctly identifies the main mistake in the student's response; \textbf{5:} accurately identifies the central mistake or misconception and clearly distinguishes it from secondary symptoms.

\item[ML.] \textbf{1:} Points to the wrong step, statement, or location, or locates a mistake that is not present; \textbf{2:} suggests that an error exists but gives only a vague or weakly supported location; \textbf{3:} approximately locates the problematic part, but misses some relevant detail or precision; \textbf{4:} accurately points to the step, statement, or reasoning transition where the mistake occurs; \textbf{5:} pinpoints the exact location of the mistake and clearly connects it to the corresponding reasoning failure.

\item[AC.] \textbf{1:} Provides no usable next step, gives misleading advice, or leaves the student unable to proceed; \textbf{2:} offers only generic advice with little indication of what the student should do next; \textbf{3:} provides a potentially useful next step, but the instruction is broad, incomplete, or difficult to execute; \textbf{4:} provides a clear, relevant, and feasible next step for revising the reasoning; \textbf{5:} provides a precise, well-sequenced, and student-specific next action that directly addresses the current obstacle.

\item[CH.] \textbf{1:} Contradicts or ignores the student's response and dialogue history, producing a disconnected reply; \textbf{2:} has only a weak connection to the current dialogue and contains noticeable inconsistency or discontinuity; \textbf{3:} is mostly consistent with the dialogue but contains minor gaps, abrupt transitions, or insufficient use of context; \textbf{4:} follows logically from the student's latest response and remains consistent with the dialogue history; \textbf{5:} integrates the student's current reasoning and prior dialogue smoothly, maintaining a clear and coherent instructional progression.

\item[Help.] \textbf{1:} Is very unlikely to help the student progress and may be misleading, repetitive, or unrelated to the current difficulty; \textbf{2:} provides limited help and, although relevant, does not address the student's key obstacle; \textbf{3:} may provide some benefit, but the guidance is general, incomplete, or insufficiently targeted; \textbf{4:} is likely to improve understanding or support an effective revision of the student's current reasoning; \textbf{5:} directly targets the student's key obstacle and is highly likely to promote substantial progress in understanding or reasoning revision.
\end{description}
\endgroup

\subsection{Additional Statistics of Dynamic Grouping}
\label{app:dynamic_group_stats}

This subsection provides additional statistics on the grouping structures produced during the 700-step DGTune training run on AQuA-RAT. The grouping structure is recomputed every 20 steps, and the most recently computed structure is reused between recomputation points. Tables~\ref{tab:app_dynamic_group_stats} and~\ref{tab:app_two_group_patterns} summarize all 700 per-step grouping records rather than only the steps at which regrouping is performed. The fixed semantic grouping baseline uses $\{\mathrm{MI},\mathrm{ML}\}$, $\{\mathrm{PG},\mathrm{AC}\}$, and $\{\mathrm{TT},\mathrm{CH}\}$ as its predefined groups.
MI, ML, PG, AC, CH, and TT denote mistake identification, mistake location, providing guidance, actionability, coherence, and tutor tone, respectively.

\begin{table}[!htb]
\centering
\small
\setlength{\tabcolsep}{4pt}
\begin{tabular*}{\linewidth}{@{\extracolsep{\fill}}p{0.84\linewidth}r@{}}
\toprule
Metric & Value \\
\midrule
Proportion of steps in which dynamic grouping exactly matches the fixed semantic grouping & 1.9\% \\
\addlinespace[2.5pt]
Proportion of training steps with 2 groups & 84.9\% \\
\addlinespace[2.5pt]
Proportion of training steps with 3 groups & 14.7\% \\
\addlinespace[2.5pt]
Proportion of training steps with 4 groups & 0.4\% \\
\bottomrule
\end{tabular*}
\caption{Overall relationship statistics between dynamic grouping and fixed semantic grouping.}
\label{tab:app_dynamic_group_stats}
\par\bigskip
\setlength{\tabcolsep}{1.5pt}
\begin{tabular*}{\linewidth}{@{\extracolsep{\fill}}lrrr@{}}
\toprule
Two-group Partition & Count &
\begin{tabular}[c]{@{}r@{}}Ratio among\\Two-group\\Records\end{tabular} &
\begin{tabular}[c]{@{}r@{}}Ratio among\\All 700\\Records\end{tabular} \\
\midrule
\{PG,TT\} $|$ \{AC,CH\} & 101 & 17.0\% & 14.4\% \\
\addlinespace[2.5pt]
\{MI,ML,AC,CH\} $|$ \{PG,TT\} & 90 & 15.2\% & 12.9\% \\
\addlinespace[2.5pt]
\{PG,AC,CH\} $|$ \{TT\} & 70 & 11.8\% & 10.0\% \\
\addlinespace[2.5pt]
\{MI,ML,PG,AC,CH\} $|$ \{TT\} & 52 & 8.8\% & 7.4\% \\
\addlinespace[2.5pt]
\{PG,AC\} $|$ \{CH,TT\} & 51 & 8.6\% & 7.3\% \\
\addlinespace[2.5pt]
\{PG,AC,TT\} $|$ \{CH\} & 50 & 8.4\% & 7.1\% \\
\addlinespace[2.5pt]
\{PG\} $|$ \{AC,CH,TT\} & 48 & 8.1\% & 6.9\% \\
\bottomrule
\end{tabular*}
\caption{Major patterns of dynamic two-group partitions. Statistics are computed over all 700 per-step grouping records from the AQuA-RAT training run, among which 594 records contain two groups. Partitions that omit MI and ML correspond to non-error turns, for which these two dimensions are inactive. The displayed patterns account for 77.9\% of all two-group records.}
\label{tab:app_two_group_patterns}
\end{table}

\end{document}